\PassOptionsToPackage{table}{xcolor}
\PassOptionsToPackage{pagebackref,breaklinks=true,colorlinks,bookmarks=false}{hyperref}
\PassOptionsToPackage{noabbrev,nameinlink,capitalize}{cleveref}
\documentclass[onecolumn,numbers]{arxiv/april_aigc}

\usepackage[utf8]{inputenc}
\usepackage{amsmath,amssymb,amsfonts}
\usepackage{fix-cm}
\usepackage{makecell,tabularx,colortbl,pifont,xspace,algorithmic}
\usepackage{xurl,enumitem,needspace}
\usepackage{fancyhdr}

\definecolor{urlcolor}{RGB}{255,105,180}
\definecolor{citecolor}{RGB}{66,168,235}
\hypersetup{
  pdftitle={Bee: Budget-Constrained Execution for Multimodal Agents},
  pdfauthor={Zhucun Xue, Guangming Yao, Yi Yuan, Xiangtai Li, Yong Liu, Jiangning Zhang},
  linkcolor=aprilblue,urlcolor=urlcolor,citecolor=citecolor
}

\DeclareCaptionFormat{custom}{{\color{aprilblue}\sffamily\textbf{#1 #2}} #3}
\titleformat*{\section}{\color{aprilblue}\Large\sffamily\bfseries}
\titleformat*{\subsection}{\color{aprilblue}\large\sffamily\bfseries}
\titleformat*{\subsubsection}{\color{aprilblue}\normalsize\sffamily\bfseries}
\renewcommand{\title}[1]{\def\titlelist{{\linespread{1}\fontsize{20pt}{23pt}\selectfont\sffamily\bfseries #1\par}}}

\definecolor{TableMuted}{HTML}{6B7280}
\definecolor{TableBand}{HTML}{F1F3F5}
\definecolor{TableFocus}{HTML}{EAF1F8}
\newcommand{\cmark}{\ding{52}\xspace}
\newcommand{\xmarkg}{\textcolor{TableMuted}{\ding{56}}\xspace}
\newcommand{\method}{\textbf{Bee}}
\newcounter{beealgorithm}

\newcolumntype{P}[1]{>{\raggedright\arraybackslash}p{#1}}
\newcolumntype{C}[1]{>{\centering\arraybackslash}p{#1}}
\newcolumntype{Z}{>{\centering\arraybackslash}X}
\newcolumntype{Y}{>{\raggedright\arraybackslash}X}
\newcommand{\papertablesetup}{%
  \small
  \renewcommand{\arraystretch}{1.14}%
  \renewcommand{\tabularxcolumn}[1]{m{##1}}%
  \setlength{\tabcolsep}{5pt}%
}
\newcommand{\papertablenote}[1]{%
  \par\smallskip
  {\footnotesize\raggedright #1\par}%
}

\title{Bee: Budget-Constrained Execution\\for Multimodal Agents}
\author[1]{Zhucun Xue}
\author[2]{Guangming Yao}
\author[2]{Yi Yuan}
\author[3]{Jason Li}
\author[1]{Yong Liu}
\author[1]{Jiangning Zhang}

\affiliation[1]{Zhejiang University}
\affiliation[2]{Ant Group}
\affiliation[3]{Nanyang Technological University}

\coverdate{\today}
\metadata[\icon{arxiv/assets/icons8-email-96.png} Email]{%
  \email{12432038@zju.edu.cn}, \email{yongliu@iipc.zju.edu.cn}, \email{186368@zju.edu.cn}}
\coversourcecode{https://github.com/xzc-zju/BEE} 
\abstract{%
  Multimodal agent workflows can use different models, tools, and
configurations to execute the same operations. A choice at one step affects both the evidence available downstream and the budget left for execution. 
We present Bee, a budget-aware framework that separates
planned operations and dependencies from execution choices, allowing
those choices to change as intermediate outputs and actual charges become
available.
Capability Cells (C-Cells) organize compatible implementations
and configurations under common input--output contracts.
The Economical Decision Engine (EDE) scores these options using task requirements and stored quality, cost, and reliability estimates.
It selects the highest-utility affordable option for one unfinished step and uses dynamic programming to allocate options across multiple steps under a shared budget for capability calls, using estimated charges.
Meanwhile execution memory retains strategy experience for planning and
observations for updating candidate estimates.
We evaluate Bee on BeeBench, covering both capability selection and end-to-end multimodal workflows. The results demonstrate that Bee achieves a favorable balance between task performance and cost through adaptive execution selection. Comparisons with existing systems and component ablations further support the effectiveness of joint model and configuration selection and the use of execution experience.
}

\begin{document}
\maketitle
\thispagestyle{plain}

\section{Introduction}
\label{sec:introduction}

\begin{figure}[!htbp]
\centering
\includegraphics[width=\textwidth]{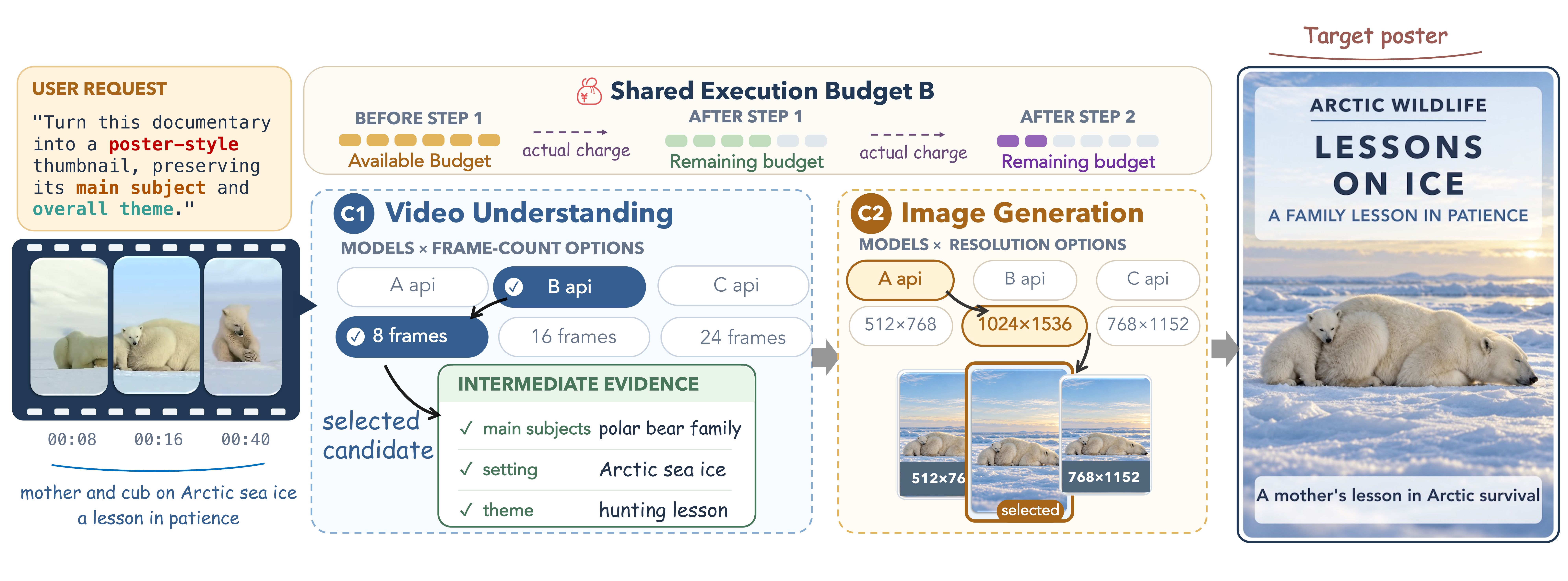}
\caption{Intermediate evidence and a shared budget link execution choices across workflow steps. In this video-to-poster example, the understanding option determines the evidence available to image generation, while its actual charge reduces the remaining budget.}
\label{fig:execution_problem}
\end{figure}

Multimodal agents combine planning by language models with
specialized models and tools to understand, edit, and generate media~\cite{shen2023hugginggpt,yang2023mmreact,wu2023visualchatgpt,lu2023chameleon}. These capabilities can be organized into multistep workflows or exposed through extensible tool systems~\cite{liang2025univa,zhou2026videoagent,zhang2026orchestrao1,openclaw2026}. A workflow specifies the required operations and their dependencies. Executing it requires choosing compatible models, tools, and
configurations according to quality and cost. For example, turning a video into a poster requires choosing a model and frame-sampling
configuration for understanding, followed by a generator and its output settings, as shown in Fig.~\ref{fig:execution_problem}. The necessary frame coverage depends on whether the poster emphasizes a brief event or the video's overall theme. The understanding step determines the content available to the generator and consumes part of the shared budget. Its output and actual charge can therefore change which generation option is appropriate. This raises an execution question: how should a workflow assign and
revise implementations and configurations under a shared budget?

Model routing and workflow configuration address related selection problems. Routing balances response quality and inference cost~\cite{ong2025routellm,zhang2024treacle}, while experience-based routing and profile-guided workflow optimization use prior executions to guide selection and configuration~\cite{zhang2026evoroute,chaudhry2026murakkab}. For a multistep media request, selection also depends on the content already produced and the resources needed by later operations. These conditions can change even when the required operations and dependencies remain fixed. Addressing this question requires a way to preserve those operations while revising their implementations and configurations as execution proceeds.

We introduce Bee to separate the operations a workflow requires from how they are executed. To support this separation, we define Capability
Cells (C-Cells), which represent media operations through their input and output contracts. Each cell groups compatible models accessed through application programming interfaces (APIs), local tools, and their supported configurations under this shared contract. The contract lets the Capability Planner connect the required operations without committing to particular models or settings. Compatible
implementations can then be substituted while the planned operations and dependencies remain intact.

Given this workflow, the Economical Decision Engine (EDE) compares the options exposed by each C-Cell using task requirements and estimates of quality, cost, and reliability. It selects the highest-utility affordable option for a single unfinished step. For multiple unfinished steps, it uses dynamic programming (DP) to maximize total utility under the shared execution budget, using estimated execution charges.
Execution Memory supplies the estimates needed before selection, updates them from call observations and available quality evaluations, and retains strategy experience for planning. After the next input-ready step executes, its output updates downstream inputs and candidate sets, while its actual charge updates the remaining budget. EDE uses this updated state and the current estimates to allocate options for the remaining steps.

We also construct BeeBench to evaluate these execution decisions at both the capability and workflow levels. The benchmark includes 588 video question-answering problems for comparing model and configuration choices on shared inputs, and 1,600 workflows covering media understanding, generation, editing, and audio processing. The workflows assess how choices across dependent steps affect task completion, output quality, and total cost. System comparisons and component analyses demonstrate the effectiveness of Bee’s execution strategy.

The contributions are as follows:
\begin{itemize}[leftmargin=1.5em,itemsep=2pt,parsep=0pt,topsep=2pt]
  \item We introduce Bee, which assigns models and configurations to planned multimedia operations within a request and revises these assignments after each call using intermediate outputs and actual charges.
  \item We define C-Cells to group compatible implementations and their supported configurations under common contracts for inputs and outputs. Execution choices can change while the workflow's operations and dependencies remain fixed.
  \item We develop EDE to score execution options using step requirements and stored quality, cost, and reliability estimates, and use DP to allocate options across multiple unfinished steps under a shared execution budget.
  \item We build BeeBench to evaluate candidate selection in video question answering and the success, quality, and total cost of template-based media workflows.
\end{itemize}

\section{Related Work}
\label{sec:related_work}

\subsection{Multimodal Agents and Workflow Optimization}
Multimodal agents combine language model reasoning with specialized models and tools. HuggingGPT and MM-REACT coordinate these capabilities for multimodal reasoning and action~\cite{shen2023hugginggpt,yang2023mmreact}, while Chameleon and ControlLLM represent tool use as executable modules or paths through a dependency graph~\cite{lu2023chameleon,liu2024controlllm}. These representations allow intermediate results to pass from perception to reasoning or media processing.

Longer media workflows require coordination across capabilities. UniVA and VideoAgent connect video understanding, processing, and editing through coordinated planning and execution~\cite{liang2025univa,zhou2026videoagent}. Orchestra-o1 coordinates specialized agents across modalities~\cite{zhang2026orchestrao1}, while OpenClaw supports general assistants with extensible tools and skills~\cite{openclaw2026}. Because results pass between operations, an upstream tool choice can affect downstream generation or editing. The suitability of a tool therefore depends on both the operation it performs and the information required by subsequent steps.

The structure of a workflow can also be optimized. Modular compilation adjusts language model calls and prompts~\cite{khattab2024dspy}, while automated agent and workflow search uses execution feedback to improve
program structure~\cite{hu2025adas,zhang2025aflow}. These methods optimize reusable programs and reduce manual workflow design. Within a given request, the required operations can remain fixed while their implementations and configurations are revised during execution.

\subsection{Efficient Agent Execution}
Execution selection determines which model to invoke and how to use it. Routing and cascades balance response quality against inference cost by selecting models or deciding when to invoke a stronger one~\cite{chen2023frugalgpt,ong2025routellm,shirkavand2025cscr}. TREACLE jointly selects models and prompting strategies using response history and the remaining budget~\cite{zhang2024treacle}.

Multimodal selection also determines how media are represented or generated. Routing for vision and language tasks uses representations of queries and models or predicted correctness to guide model selection~\cite{wang2026arms,zeng2026relope}. For image generation, DiffAgent predicts API specifications containing both a model and its generation parameters~\cite{zhao2024diffagent}. In OctoT2I, tool profiles, memory for the current prompt, and quality feedback support selection over successive rounds while accounting for cost~\cite{jiang2026octot2i}. Video understanding methods select frames and tokens according to the query, controlling the visual information supplied to the model~\cite{hu2025mllmframes,shi2025staticdynamic,lin2026videorouter}. These choices must also satisfy the input and output requirements of the surrounding workflow.

Sharing a budget extends selection across calls. Prior studies allocate budgets across query streams and sessions with multiple turns~\cite{panda2025adaptivebudgetrouting,xu2026seqroute}, or optimize module implementations, model choices, and serving configurations within programs and workflows~\cite{nie2025foundationmodelprograms}. Comparing allocations requires estimates of candidate quality and cost. Execution experience can inform these estimates: agent memory retains lessons that can be reused in later tasks~\cite{shinn2023reflexion,zhao2024expel}, ToolMem learns tool capabilities from output feedback to predict performance~\cite{xiao2025toolmem}, and routing methods use interaction histories and execution records to select models~\cite{zhang2026mtrouter,zhang2026evoroute}. Under a shared budget,
these estimates inform which options remain affordable across the unfinished workflow.

Murakkab separates workflow logic from execution configuration~\cite{chaudhry2026murakkab}. Execution profiles guide its model, tool, and resource configurations under service-level objectives as demand and resource availability change. Bee focuses on allocation within a single multimedia request whose operations and dependencies have already been planned. It selects compatible implementations and configurations across unfinished steps under a shared execution budget, revising the allocation after each call using intermediate outputs and observed charges.

\section{Method}
\label{sec:method}

\begin{figure}[!htbp]
  \centering
  \includegraphics[width=\textwidth]{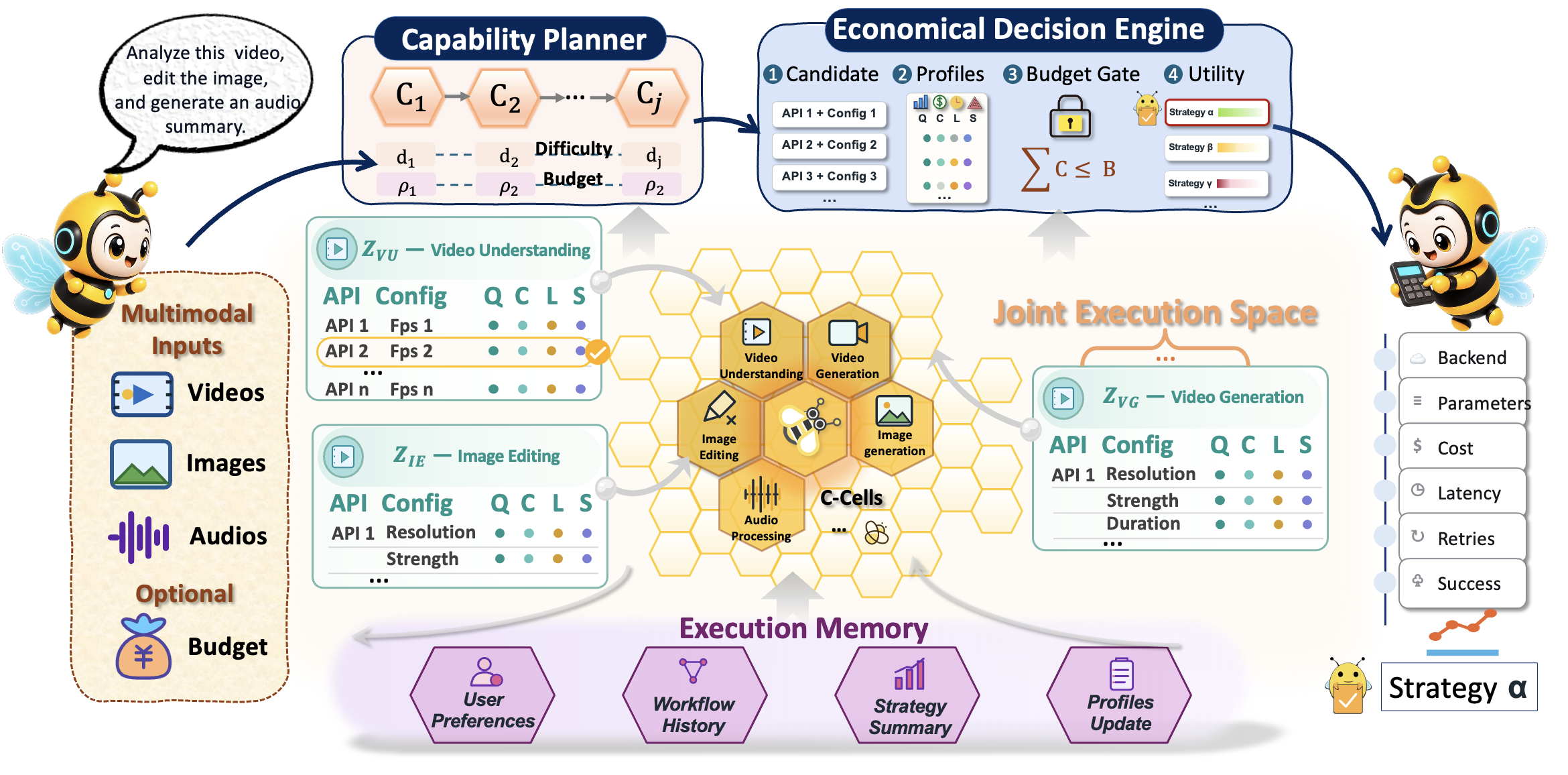}
  \caption{Bee connects capability planning to execution selection. The Capability Planner specifies operations and dependencies through C-Cells, which provide compatible implementations and configurations to EDE. EDE allocates these choices under the remaining execution budget using estimates from Execution Memory. Call outputs, charges, and available feedback inform subsequent allocations.}
  \label{fig:framework}
  
\end{figure}

Executing a multimodal request requires deciding which operations to perform and which models, tools, and configurations to use for them. Bee separates these decisions through C-Cells: the Capability Planner specifies operations and dependencies, while EDE assigns execution options using quality, cost, and reliability estimates from Execution Memory. This separation allows compatible implementations and settings to change as intermediate outputs arrive and the remaining budget is updated. At each round, EDE allocates options across unfinished steps and executes the next step with available inputs. Figure~\ref{fig:framework} shows how these components interact during one execution round.

\subsection{Problem Formulation}
\label{sec:formulation}
A multimodal task $T$ specifies input media, a desired output, and task requirements. The Planner represents the required operations and their data dependencies as a workflow. For example, producing a poster from a video requires video understanding to supply content for image generation. The output of each step must satisfy the input requirements of its successors. Each operation can use different model APIs or local tools with their supported configurations. The allocation therefore compares compatible options across all unfinished steps, accounting for their combined expenditure under the shared execution budget.

At one allocation round, reindex the $m$ unfinished steps by $j=1,\ldots,m$. Let $\mathcal Z_j$ contain the compatible execution options for step $j$, where each option specifies an implementation and its configuration. Denote the utility and estimated charge of option $z_j$ by $u_j(z_j)$ and $\hat c_j(z_j)$, respectively. Given the available execution budget $B$, Bee selects an allocation $\mathbf z=(z_1,\ldots,z_m)$, with $z_j\in\mathcal Z_j$ for $j=1,\ldots,m$, to maximize total utility:
\begin{equation}
\label{eq:bee-objective}
\begin{aligned}
\max_{\mathbf z}\quad
& \sum_{j=1}^{m}u_j(z_j)\\
\text{s.t.}\quad
& \sum_{j=1}^{m}\hat c_j(z_j)\le B.
\end{aligned}
\end{equation}
The specified budget is an upper limit on execution spending, shared by all unfinished steps. EDE uses estimated charges for allocation and updates the remaining balance from realized charges after each call. Utility measures task suitability while accounting for cost and service reliability. API prices, expected usage, and available execution records provide the charge estimates used to assess affordability before execution. Bee recomputes the allocation after each call because both the inputs and the remaining budget may change.

\subsection{C-Cells}
\label{sec:cells}
Constructing the candidate sets requires a common description of each operation across implementations with different interfaces and configuration options. We represent each operation type as a C-Cell, which groups model APIs and local tools with their supported configurations under a common contract for inputs and outputs. This contract lets the Planner specify capabilities and dependencies while leaving implementation choices to EDE during execution.

For cell $C_i$, let $\mathcal A_i$ contain its implementations and $\Theta_i(a)$ the configurations supported by implementation $a$. Its option set is
\begin{equation}
\label{eq:bee-04}
\mathcal Z_i^{\mathrm{cell}}
=\{(a,\theta):a\in\mathcal A_i,\ \theta\in\Theta_i(a)\}.
\end{equation}
An option $z=(a,\theta)$ specifies both the implementation and its configuration, such as the model and frame count for video understanding. The available configurations depend on the chosen API or tool.

The Capability Planner uses these contracts to turn the request into C-Cell invocations and data dependencies. Each invocation corresponds to a workflow step, and the same cell can be reused across steps. The set $\mathcal Z_j$ contains the cell's options that satisfy the requirements for step $j$'s inputs and outputs. Capability adapters translate the common request into the selected API's or tool's arguments and return outputs suitable for downstream steps.

\subsection{EDE}
\label{sec:ede}
The planned operations and their compatible candidates establish the choices available for execution. Allocating the budget among them requires estimates of quality, cost, and service reliability. EDE obtains these estimates from Execution Memory, compares them against step requirements, and selects implementations and configurations for the unfinished steps.

\subsubsection{Candidate utility}
\label{sec:ede-allocation}
The Planner interprets the user's request and input media to supply the step requirements needed for these comparisons. At decision round $t$, the requirement vector $\mathbf x_{j,t}$ describes the quality, evidence coverage, and precision required at step $j$. EDE compares these requirements with the candidates' supported configurations and the quality, cost, and reliability estimates supplied by Execution Memory. These requirements also reflect the user's preference for quality and cost, either stated in the request or confirmed previously. This preference affects choices within an explicit budget without relaxing its limit.

For C-Cell $C_i$ invoked at step $j$, the scoring rule $g_i(\mathbf x_{j,t},z)$ combines candidate quality, configuration suitability, and cost. All C-Cells use this structure with capability-specific resource mappings, such as frame count for video understanding and resolution for image generation. Quality, resource settings, and estimated charges are normalized within the step's candidate pool. Task demands and the user's cost preference determine their relative weights, while suitability terms compare the candidate's quality tier and resource setting with the step's requirements. EDE incorporates a penalty based on the estimated service-failure rate $\hat f_t(z)$, defining candidate utility as
\begin{equation}
\label{eq:bee-utility}
u_{j,t}(z)=s_j\big[g_i(\mathbf x_{j,t},z)
-\lambda_{r,j}\hat f_t(z)\big].
\end{equation}
Here $s_j$ is the importance assigned to the step's C-Cell, and $\lambda_{r,j}$ weights the service-failure penalty according to the step's quality and resource demands.

\subsubsection{Budget allocation}
\label{sec:ede-solver}
The shared limit couples choices across unfinished steps: expenditure on one step leaves less budget for the others. At each round, EDE solves Eq.~\eqref{eq:bee-objective} for the unfinished steps using the current candidate sets $\mathcal Z_{j,t}$, utilities $u_{j,t}$, estimated charges $\hat c_{j,t}$, and remaining budget $B_t$. These quantities are held fixed during each solve. It selects the highest-utility affordable option for a single unfinished step. For multiple unfinished steps, dynamic programming (DP) maximizes the discretized additive utility under the shared budget for the current estimates. Let $u_{jk}$ and $\hat c_{jk}$ be the utility and estimated charge in USD of candidate $k$ among the $K_j$ options for step $j$. For a monetary unit $\Delta>0$, define the integer charge $w_{jk}=\lceil\hat c_{jk}/\Delta\rceil$ and budget capacity $M=\lfloor B_t/\Delta\rfloor$. Let $D_j(b)$ be the highest cumulative utility of assigning one option to each of the first $j$ steps using exactly $b$ units. Initialize $D_0(0)=0$ and all other states to $-\infty$. The recurrence and final budget state are
\begin{equation}
\begin{aligned}
D_j(b)&=\max_{\substack{1\leq k\leq K_j\\w_{jk}\leq b}}
\{D_{j-1}(b-w_{jk})+u_{jk}\},\\
b^*&\in\arg\max_{0\leq b\leq M}D_m(b).
\end{aligned}
\label{eq:appendix-dp-recursion}
% \label{eq:bee-11}
\end{equation}
If a finite final state exists, backtracking from $(m,b^*)$ recovers one option per unfinished step. Otherwise, no allocation is executed. The maximization over $b\le M$ permits unused budget and determines the expenditure across steps jointly.

\subsubsection{Execution and subsequent decisions}
\label{sec:ede-execution}
The allocation covers all unfinished steps, but each round executes only the next step whose inputs are available. Before dispatch, the adapter validates compatibility and checks the estimated charge against the remaining budget; EDE reallocates if either check fails. The observed charge updates the remaining budget, while a valid output completes the step and supplies input to its successors. EDE then reallocates using the updated memory, available inputs, and remaining budget. The planner revises the workflow only when the required operations change. Execution ends when the task is complete or no executable option remains within budget. Algorithm~\ref{alg:bee} summarizes this process.

\begin{figure}[!htbp]
\refstepcounter{beealgorithm}
\label{alg:bee}
\small
\setlength{\fboxsep}{5pt}
\noindent\colorbox{TableFocus}{%
  \parbox{\dimexpr\linewidth-2\fboxsep\relax}{%
    \strut\textbf{Algorithm~\thebeealgorithm}\quad
    \textbf{Bee execution selection}\strut}}
\par\smallskip
\begingroup
\setlength{\tabcolsep}{4pt}
\renewcommand{\arraystretch}{1.08}
\noindent\begin{tabularx}{\linewidth}{@{}lY@{}}
\textbf{Input} & Task $T$; execution budget $B$; configured C-Cells and
scoring parameters; execution memory. \\
\textbf{Output} & Task output, completion status, and execution record.
\end{tabularx}
\endgroup
\par\smallskip\hrule height 0.4pt\smallskip
\begin{algorithmic}[1]
\STATE \textbf{Plan.} Construct the workflow and step profiles.
\WHILE{unfinished steps remain}
  \STATE \textbf{Allocate.} Refresh candidates, utilities, estimated costs, and remaining budget.
  \STATE Select directly for one step; otherwise solve by DP.
  \STATE \textbf{if} no feasible allocation exists \textbf{then break}.
  \STATE \textbf{Execute.} Prepare the next input-ready request.
  \IF{compatibility or cost checks invalidate the allocation}
    \STATE Refresh candidate information; \textbf{continue}.
  \ENDIF
  \STATE Execute; record expenditure and service outcome.
  \STATE Mark the step complete only if its output is valid.
  \STATE \textbf{Update.} Refresh inputs and budget; update Memory when enabled.
  \STATE Revise the workflow only if required operations change.
  \STATE \textbf{if} no executable options remain \textbf{then break}.
\ENDWHILE
\RETURN Task output, completion status, and execution record
\end{algorithmic}
\smallskip\hrule height 0.4pt
\end{figure}

\subsection{Execution Memory}
\label{sec:memory}
Execution Memory supplies performance estimates to EDE and strategy experience to the Capability Planner. Candidate-quality records are indexed by the C-Cell, implementation, and complete configuration, so observations for different settings remain distinct. Independent capability tests initialize their quality means and scored-observation counts; candidates without measured quality use configured priors. API-level operating profiles separately retain usage, cost, latency, and service outcomes. These records provide the quality, charge, and failure estimates needed to compare compatible execution options.

After each attempted call, Memory records usage, the observed charge, latency, and the service outcome. With updates enabled, these observations refresh the operating profiles used to estimate later calls under their workloads and configurations. Content quality is updated when a score can be attributed to the executed candidate, using a direct task metric, explicit user feedback, or an independent content evaluation. Each valid score updates that candidate's cumulative quality mean and observation count; missing feedback leaves its quality record unchanged. Service success and content quality are tracked separately. The updated estimates enter subsequent EDE allocations, while realized charges update the current task's remaining budget.

Completed-task traces provide experience for later planning. Once a task's result is locked, successful execution paths are summarized into reusable strategies, while failure records retain the failed stage, cause, and avoidance guidance. The Planner retrieves experience from the same high-level intent category, together with relevant user preferences, to inform the operations and requirements of a new workflow. Candidate and API profiles then support EDE's implementation and configuration choices within that workflow. Feedback affects decisions made after it becomes available. Disabling Memory updates preserves access to the initial records while the active task's inputs, outputs, expenditure ledger, and failure exclusions continue to advance.

\section{BeeBench}
\label{sec:benchmark}

\subsection{Task Construction}
\begin{figure}[!htbp]
\centering
\setlength{\tabcolsep}{3pt}
\begin{tabular}{@{}cc@{}}
\includegraphics[height=0.30\textwidth]{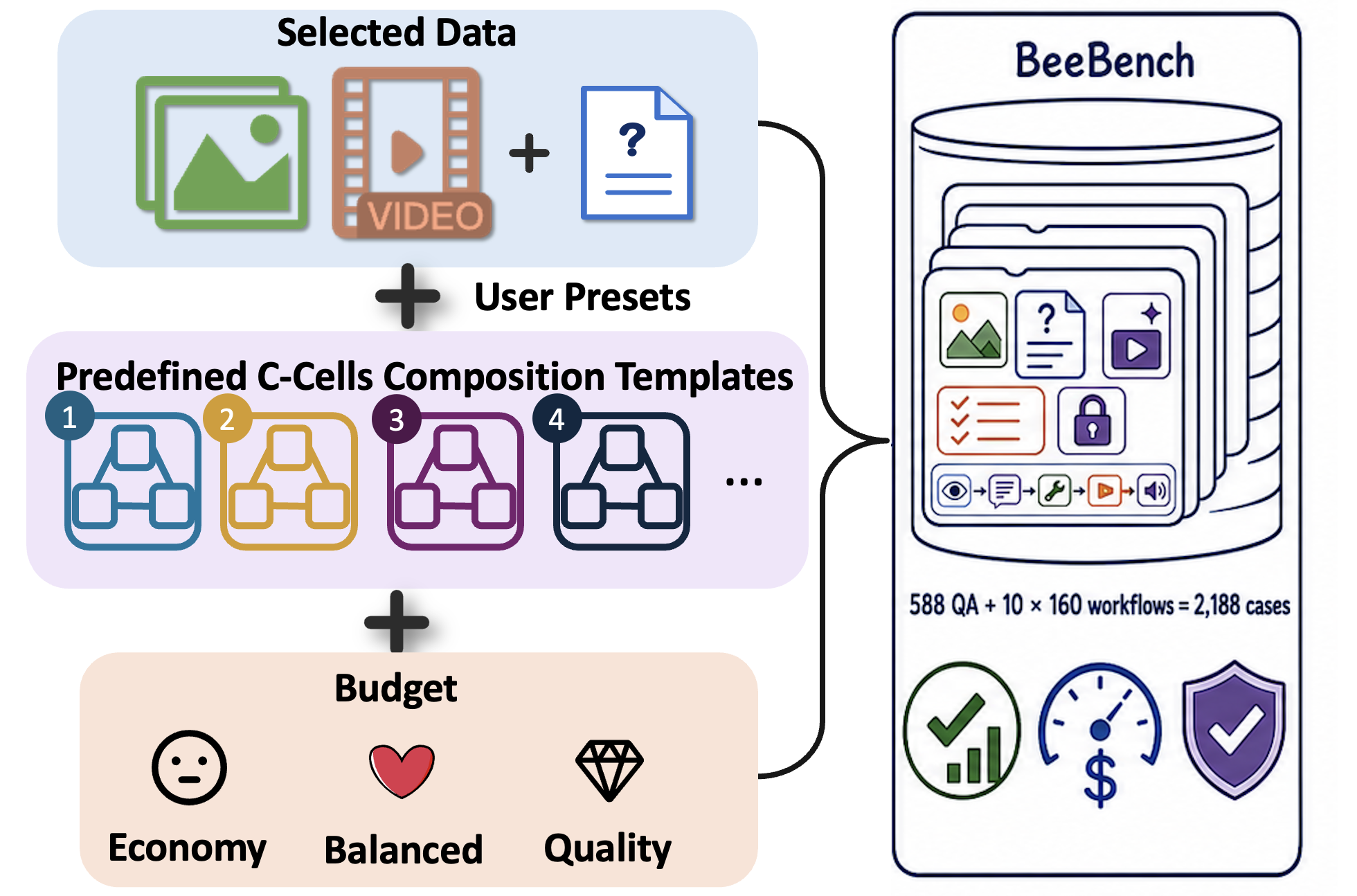} &
\includegraphics[height=0.30\textwidth]{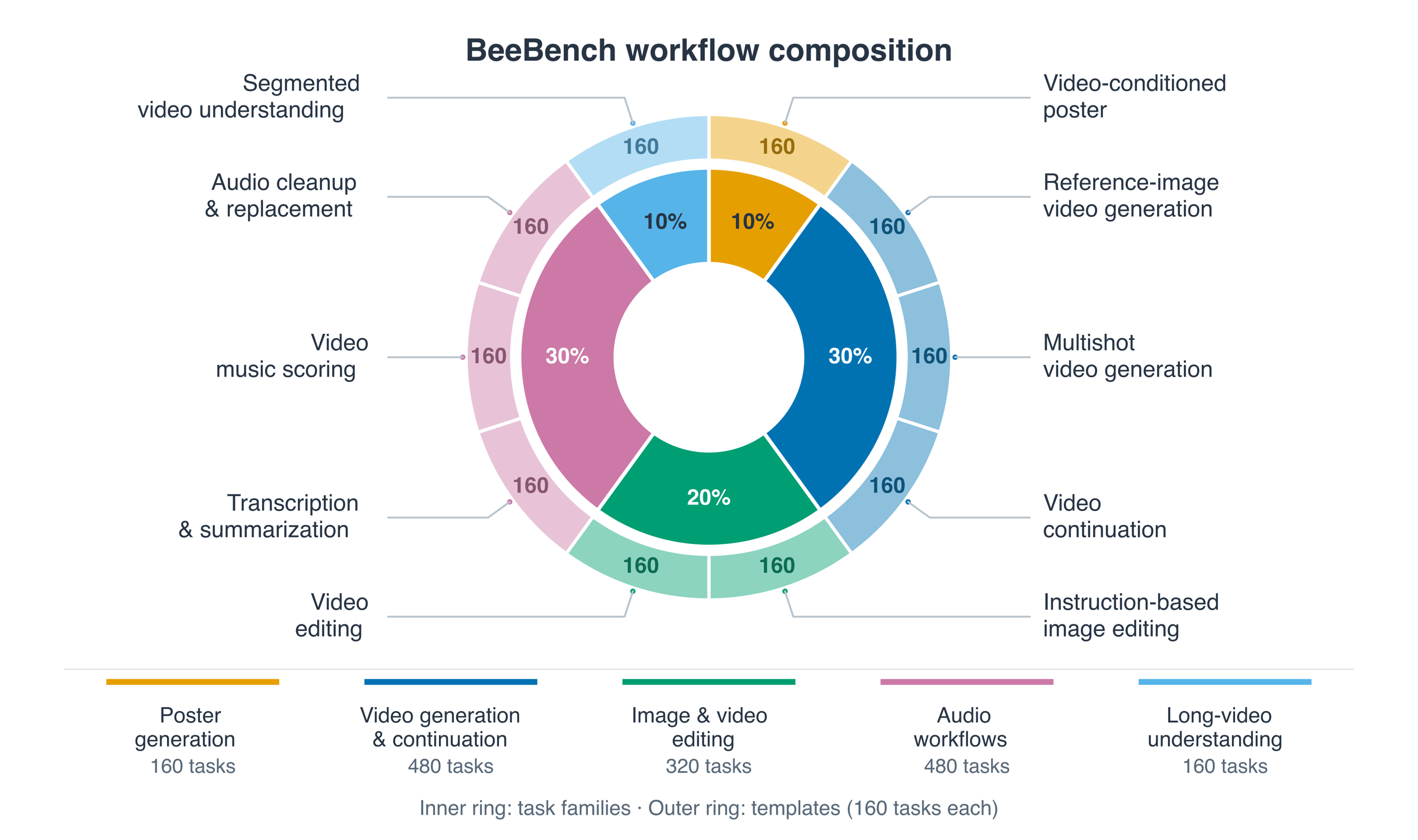} \\
\small (a) Task construction & \small (b) Workflow composition
\end{tabular}
\caption{BeeBench task construction and workflow composition. (a) Video content supports question construction; source media, task requirements, and capability templates define multimodal workflows. (b) The inner ring shows task families and their shares; the outer ring shows ten templates with 160 tasks each. Colors identify task families.}
\label{fig:beebench-overview}
\label{fig:beebench-construction}
\label{fig:beebench-workflows}
\end{figure}

BeeBench evaluates how multimodal agents complete media understanding and creation tasks with a given budget. It contains video question-answering and workflow tasks, each with specified source media, output requirements, and evaluation criteria. In the video-question budget comparison, the inputs and output requirements remain fixed as the execution allowance changes, allowing the effects of execution choices to be examined on the same tasks. Figure~\ref{fig:beebench-overview} presents the construction process and workflow task composition.

The video question-answering set contains 588 questions from 49 Video-MME videos~\cite{fu2024videomme}. We use a multimodal model to construct four-option questions from the video content and auxiliary subtitles. The questions cover four types of understanding: global content, temporal relations, visual details, and reasoning. Each type has three target difficulty levels, giving 12 questions per video. The questions and reference answers support accuracy evaluation under different execution choices.

To evaluate workflows that connect media capabilities, we also use source media from Video-MME, MagicBrush~\cite{zhang2023magicbrush}, OpenS2V-Eval~\cite{yuan2025opens2vnexus}, and UltraVideo~\cite{xue2025ultravideo}. We define ten templates that specify media inputs, target artifacts, and capability dependencies. Each template contains 160 tasks, giving 1,600 distinct workflow tasks. Each task has three settings with different execution budgets and preferences for quality and cost. Figure~\ref{fig:beebench-overview}(b) groups the templates into five task families according to their primary goals.

\subsection{Evaluation Protocol}
\label{sec:protocol}
Video question answering is evaluated by accuracy against the reference answers. GPT-5.5 judge uses task-specific rubrics to evaluate completion and quality from the final artifacts of the 1,600 workflow tasks. The three quality dimensions are task alignment, preservation, and output quality, with equal weight. System names, selected APIs, routes, and costs are hidden from the judge.

For $N$ assigned tasks, let $a_i$ indicate satisfaction of the task's required conditions and let $q_i$ be quality score. We report task success rate (TSR) and mean quality for all assigned tasks:
\begin{equation}
\label{eq:metrics}
\begin{aligned}
\mathrm{TSR}&=\frac{1}{N}\sum_{i=1}^{N}a_i,\\
Q_{\mathrm{all}}&=\frac{1}{N}\sum_{i=1}^{N}q_i.
\end{aligned}
\end{equation}
Tables express TSR as a percentage and abbreviate $Q_{\mathrm{all}}$ as Quality. For a valid artifact, $q_i$ is the mean of the three dimension scores, each on a scale from 1 to 5. Execution failures and invalid artifacts receive zero. Valid outputs that miss a semantic requirement can receive partial quality credit with $a_i=0$. All reported means include every assigned task with equal weight; budget levels are evaluated separately. Costs are measured in United States dollars (USD) per attempted task. Execution budgets apply to capability calls, while total workflow cost includes both agent calls and capability execution.

\section{Experiments}
\label{sec:experiments}

We evaluate Bee on BeeBench's video question answering and multimodal
workflow tasks using the accuracy, TSR, Quality, and cost measures
defined in Section~\ref{sec:benchmark}.

\subsection{Comparison with Baselines}
We compare Bee with UniVA, VideoAgent, Orchestra-o1, and OpenClaw on
video understanding and the four media workflow families.

\subsubsection{Video understanding}
We begin with video question answering, where reference answers allow
correctness to be measured directly. This setting evaluates Bee's model
and input-configuration selection within a single capability.

\begin{table}[!htbp]
\caption{Results and costs for video understanding on BeeBench.}
\label{tab:vu}
\centering
\papertablesetup
\setlength{\tabcolsep}{4pt}
\begin{tabularx}{\linewidth}{P{0.16\linewidth}*{7}{Z}}
\toprule
\multirow{2.5}{*}{\textbf{System}} &
\multicolumn{2}{c}{\textbf{Adaptive selection}} &
\multicolumn{2}{c}{\textbf{Task outcome and input}} &
\multicolumn{3}{c}{\textbf{Mean cost (USD/question)}} \\
\cmidrule(lr){2-3}\cmidrule(lr){4-5}\cmidrule(lr){6-8}
& API & Frames & \makecell{Accuracy $\uparrow$\\(\%)} & Frames &
Agent $\downarrow$ & Execution $\downarrow$ & Total $\downarrow$ \\
\midrule
UniVA & \xmarkg & \xmarkg & 91.84 & 24.00 & 0.0248 & 0.0037 & 0.0285 \\
VideoAgent & \cmark & \xmarkg & 91.50 & 24.00 & 0.0502 & 0.0035 & 0.0537 \\
Orchestra-o1 & \cmark & \cmark & 89.97 & 18.97 & 0.0251 & 0.0035 & 0.0286 \\
OpenClaw & \cmark & \xmarkg & 91.84 & 24.00 & 0.0909 & 0.0031 & 0.0940 \\
\rowcolor{TableFocus}
\textbf{Bee} & \cmark & \cmark & 93.54 & 19.31 &
0.0230 & 0.0012 & 0.0242 \\
\bottomrule
\end{tabularx}
\papertablenote{The Frames value under task outcome and input is the mean number of input frames per question. Agent covers planning and other agent calls; Execution covers capability calls;
Total is their sum.}
\end{table}

Bee achieves 93.54\% accuracy at a mean total cost of \$0.0242 per
question (Table~\ref{tab:vu}). Its accuracy is 1.70 percentage points
above UniVA and OpenClaw, the most accurate baselines, while total cost
is 15.1\% below UniVA, the least costly baseline. Bee also uses fewer
frames on average than the fixed 24-frame baselines. Relative to
Orchestra-o1, which uses a similar mean number of frames, Bee obtains
higher accuracy and lower total cost. The accuracy gain thus coexists
with economical use of visual input.

Bee reduces both capability-execution expenditure and
agent-call overhead. Its total cost is 74.3\% below OpenClaw's, with
most of the difference arising from agent calls. The savings therefore
extend beyond capability calls to the planning and coordination needed
to answer a question. Together, the accuracy and cost results show that
Bee can execute video understanding more economically while improving
answer correctness.

\begin{table}[!htbp]
\caption{Task outcomes and total costs on supported media workflows.}
\label{tab:multimodal}
\centering
\papertablesetup
\setlength{\tabcolsep}{4pt}
\begin{tabularx}{\linewidth}{Y*{4}{Z}}
\toprule
\textbf{System} & \makecell{Task\\support} &
\makecell{TSR $\uparrow$\\(\%)} &
\makecell{Quality $\uparrow$\\(0 to 5)} &
\makecell{Total cost $\downarrow$\\(USD/task)} \\
\midrule
\rowcolor{TableBand}
\multicolumn{5}{l}{\textbf{(a) Image generation}} \\
UniVA & \cmark & 18.75 & 3.04 & 0.1020 \\
VideoAgent & \xmarkg & -- & -- & -- \\
Orchestra-o1 & \cmark & 43.75 & 3.83 & 0.2362 \\
OpenClaw & \cmark & 75.00 & 3.98 & 0.1645 \\
\rowcolor{TableFocus}
\textbf{Bee} & \cmark & 75.00 & 4.03 & 0.0809 \\
\addlinespace[3pt]
\rowcolor{TableBand}
\multicolumn{5}{l}{\textbf{(b) Image editing}} \\
UniVA & \cmark & 75.00 & 4.09 & 0.0311 \\
VideoAgent & \xmarkg & -- & -- & -- \\
Orchestra-o1 & \cmark & 93.75 & 4.44 & 0.1211 \\
OpenClaw & \cmark & 81.25 & 4.14 & 0.0837 \\
\rowcolor{TableFocus}
\textbf{Bee} & \cmark & 100.00 & 4.46 & 0.0238 \\
\addlinespace[3pt]
\rowcolor{TableBand}
\multicolumn{5}{l}{\textbf{(c) Video generation}} \\
UniVA & \cmark & 68.75 & 3.51 & 0.6456 \\
VideoAgent & \xmarkg & -- & -- & -- \\
Orchestra-o1 & \cmark & 68.75 & 3.44 & 0.8566 \\
OpenClaw & \cmark & 62.50 & 3.33 & 0.5185 \\
\rowcolor{TableFocus}
\textbf{Bee} & \cmark & 63.13 & 3.29 & 0.4600 \\
\addlinespace[3pt]
\rowcolor{TableBand}
\multicolumn{5}{l}{\textbf{(d) Audio processing}} \\
UniVA & \xmarkg & -- & -- & -- \\
VideoAgent & \cmark & 25.00 & 1.30 & 0.2320 \\
Orchestra-o1 & \cmark & 62.50 & 3.59 & 0.2388 \\
OpenClaw & \cmark & 56.25 & 4.06 & 0.2773 \\
\rowcolor{TableFocus}
\textbf{Bee} & \cmark & 62.50 & 4.01 & 0.0516 \\
\bottomrule
\end{tabularx}
\papertablenote{The dash indicates an unsupported task. Metrics include
all assigned cases.}
\end{table}

\subsubsection{Multimodal workflows}
The video question answering results show that Bee can increase
accuracy while reducing cost within a single capability. Composite
workflows additionally require each operation to produce information
that supports later steps. We evaluate Bee's ability to coordinate
compatible models and configurations across these dependencies under
a shared budget, measuring task completion and artifact quality.

Bee achieves the highest or joint-highest TSR in image generation,
image editing, and audio processing, with the lowest total cost in
all four workflow families (Table~\ref{tab:multimodal}). In image
generation, it matches OpenClaw's TSR and attains higher mean Quality
at less than half its total cost. In image editing, TSR reaches 100\%,
6.25 percentage points above the strongest baseline, and mean Quality
is also highest. These image results combine successful task completion
with improved artifact quality at lower expenditure. For audio
processing, Bee matches the highest TSR at a total cost 77.8\% below
the least costly baseline.

In video generation, Bee's lower total cost is accompanied by lower
TSR than UniVA and Orchestra-o1 and lower Quality than all three
supported baselines. Across these comparisons, Bee demonstrates
economical coordination of composite media tasks, maintaining strong
task completion in image and audio workflows. Video generation retains
a tradeoff between expenditure, task success, and artifact quality.

\Needspace{8\baselineskip}
\subsection{Analysis of Execution Selection}

\subsubsection{EDE and Execution Memory}
Adaptive selection changes what is executed, while Memory updates
change the estimates and planning experience used to choose it. We
compare four combinations of EDE and Memory updates, starting from
the same candidate pool and initial memory state
(Table~\ref{tab:ablations}). Disabling EDE fixes models and configurations
at their defaults; disabling Memory updates preserves the initial
strategy experience and candidate profiles.

\begin{table}[!htbp]
\caption{Performance with four combinations of EDE and Memory.
Accuracy for video understanding is computed over 588 questions.}
\label{tab:ablations}
\centering
\papertablesetup
\begin{tabularx}{\textwidth}{C{0.08\linewidth}C{0.08\linewidth}ZcZZZ}
\toprule
\multirow{2.5}{*}{\textbf{Memory}} & \multirow{2.5}{*}{\textbf{EDE}} &
\multicolumn{2}{c}{\textbf{Video understanding}} &
\multicolumn{3}{c}{\textbf{Open-ended workflows}} \\
\cmidrule(lr){3-4}\cmidrule(lr){5-7}
& & \makecell{Accuracy $\uparrow$\\(\%)} &
\makecell{Execution cost $\downarrow$\\(USD/question)} &
\makecell{TSR $\uparrow$\\(\%)} & \makecell{Quality $\uparrow$\\(0 to 5)} &
\makecell{Total cost $\downarrow$\\(USD/task)} \\
\midrule
\xmarkg & \xmarkg & 91.33 & 0.0032 & 64.06 & 3.70 & 0.2100 \\
\xmarkg & \cmark & 93.20 & 0.0015 & 68.75 & 3.88 & 0.1700 \\
\cmark & \xmarkg & 92.01 & 0.0032 & 65.63 & 3.76 & 0.2100 \\
\rowcolor{TableFocus}
\cmark & \cmark & 93.54 & 0.0012 & 75.13 & 3.95 & 0.1541 \\
\bottomrule
\end{tabularx}
\end{table}

With Memory held fixed, enabling EDE improves task performance and
reduces cost in both domains. Memory updates also improve task outcomes
when models and configurations remain fixed, while the displayed mean
costs remain unchanged. Fixed execution defaults still allow retrieved
strategy experience to inform task decomposition and step instructions,
so accumulated experience can affect the content produced by the
workflow.

With EDE enabled, Memory updates accompany both improved task metrics
and lower costs. EDE uses the updated candidate and operating profiles
when selecting implementations and configurations, connecting
experience to the allocation of execution resources. The
full configuration reaches a workflow TSR of 75.13\%, with total cost
approximately 26.6\% below the variant disabling both EDE and Memory
updates. The complementary gains show that Bee can use accumulated
experience to inform subsequent planning and improve execution selection:
Memory updates the information available for these decisions, and EDE
uses it to choose more effective and economical execution options.

\subsubsection{Joint model and configuration selection}
The gains with EDE are obtained when both model and configuration
choices can change. Holding one dimension fixed tests whether the
flexibility of the other is sufficient to retain the performance and
cost benefits. We compare model-only, configuration-only, and joint
adaptation under the same Balanced execution cap for each request.
Workflow C-Cells share this budget. The two restricted policies hold
configurations and backends fixed, respectively.

\begin{table}[!htbp]
\caption{Model and configuration selection for video understanding and
open-ended workflows. The three policies use the same Balanced execution
budget for each request.}
\label{tab:joint-selection}
\centering
\papertablesetup
\setlength{\tabcolsep}{4pt}
\begin{tabularx}{\linewidth}{lC{0.078\linewidth}C{0.078\linewidth}ZcZZc}
\toprule
\multirow{2.5}{*}{\textbf{Selection policy}} &
\multicolumn{2}{c}{\textbf{Adaptive selection}} &
\multicolumn{2}{c}{\textbf{Video understanding}} &
\multicolumn{3}{c}{\textbf{Open-ended workflows}} \\
\cmidrule(lr){2-3}\cmidrule(lr){4-5}\cmidrule(lr){6-8}
& Model & Config. & \makecell{Accuracy $\uparrow$\\(\%)} &
\makecell{Execution cost $\downarrow$\\(USD/question)} &
\makecell{TSR $\uparrow$\\(\%)} &
\makecell{Quality $\uparrow$\\(0 to 5)} &
\makecell{Total cost $\downarrow$\\(USD/task)} \\
\midrule
Model only & \cmark & \xmarkg & 91.67 & 0.0016 & 70.94 & 3.86 & 0.1880 \\
Configuration only & \xmarkg & \cmark & 91.16 & 0.0029 & 69.44 & 3.90 & 0.1731 \\
\rowcolor{TableFocus}
\textbf{Joint selection} & \cmark & \cmark & \textbf{93.54} & \textbf{0.0012} & 75.13 & 3.95 & 0.1541 \\
\bottomrule
\end{tabularx}
\end{table}

Joint adaptation achieves the highest task metrics at the lowest cost
in Table~\ref{tab:joint-selection}. Video-understanding accuracy exceeds
model-only and configuration-only adaptation by 1.87 and 2.38 percentage
points, respectively; workflow TSR improves by 4.19 and 5.69 percentage
points, with lower total cost. Fixing either dimension restricts the
available execution options: a chosen model may require a different
input configuration to suit the task, and a useful configuration may
be available on a different backend. The advantage under a common
budget supports Bee's ability to select effective model and
configuration pairs, using the available execution choices more
efficiently than either restricted policy.

\begin{table}[!htbp]
\caption{Accuracy, execution cost, and latency of fixed candidates and
adaptive selection.}
\label{tab:vu-grid}
\centering
\papertablesetup
\begin{tabularx}{\linewidth}{Y*{3}{Z}}
\toprule
\textbf{Frames or policy} & \makecell{Accuracy $\uparrow$\\(\%)} &
\makecell{Cost $\downarrow$\\(USD)} & \makecell{Latency $\downarrow$\\median (s)} \\
\midrule
\rowcolor{TableBand}
\multicolumn{4}{l}{\textbf{Gemini 2.5 Flash}} \\
8 & 79.42 & 0.0002 & 3.835 \\
16 & 84.52 & 0.0004 & 4.245 \\
24 & 86.05 & 0.0005 & 4.503 \\
\addlinespace[3pt]
\rowcolor{TableBand}
\multicolumn{4}{l}{\textbf{Qwen3.5 Omni Flash}} \\
8 & 80.61 & 0.0004 & 1.001 \\
16 & 85.37 & 0.0008 & 1.302 \\
24 & 86.39 & 0.0011 & 1.576 \\
\addlinespace[3pt]
\rowcolor{TableBand}
\multicolumn{4}{l}{\textbf{Gemini 3 Flash}} \\
8 & 83.67 & 0.0011 & 4.137 \\
16 & 89.29 & 0.0022 & 4.521 \\
24 & 92.01 & 0.0032 & 4.791 \\
\addlinespace[3pt]
\rowcolor{TableFocus}
\textbf{Bee} & 93.54 & 0.0012 & 4.375 \\
\bottomrule
\end{tabularx}
\papertablenote{Each fixed candidate uses the same model and frame count
for every question; Bee selects both per question. Cost is the mean
cost of capability execution per question, excluding agent calls.
Latency is reported as the median in seconds.}
\end{table}

For each fixed model in Table~\ref{tab:vu-grid}, increasing the frame
count raises both accuracy and execution cost. The input setting also
changes a backend's value relative to other options. Qwen3.5 Omni Flash
with 24 frames is more accurate than Gemini 3 Flash with eight frames
at the same displayed execution cost. The model name alone therefore
provides an incomplete basis for comparing execution options; the
quality and charge apply to a specific model and input configuration.

Bee selects these pairs per question and reaches 93.54\% accuracy.
Compared with the most accurate fixed pair, Gemini 3 Flash with 24
frames at 92.01\%, it reduces execution cost by 63.4\%, computed from
unrounded means. This comparison shows that Bee can match the model and
visual input size to individual questions, achieving higher accuracy
at lower cost than using the most accurate fixed pair for every request.

\subsubsection{Execution history and cost estimation}
The fixed candidates are compared using measured mean costs, whereas
EDE must judge affordability before a call is executed. Cost-estimation
error can therefore change which options appear feasible under the
shared budget. An overestimated cost can
exclude an affordable candidate or make it appear less attractive
relative to other options. Execution Memory stores resource use and
costs from past calls and uses these observations to refine the
initial estimates.

\begin{figure}[!htbp]
\centering
\includegraphics[width=0.63\linewidth]{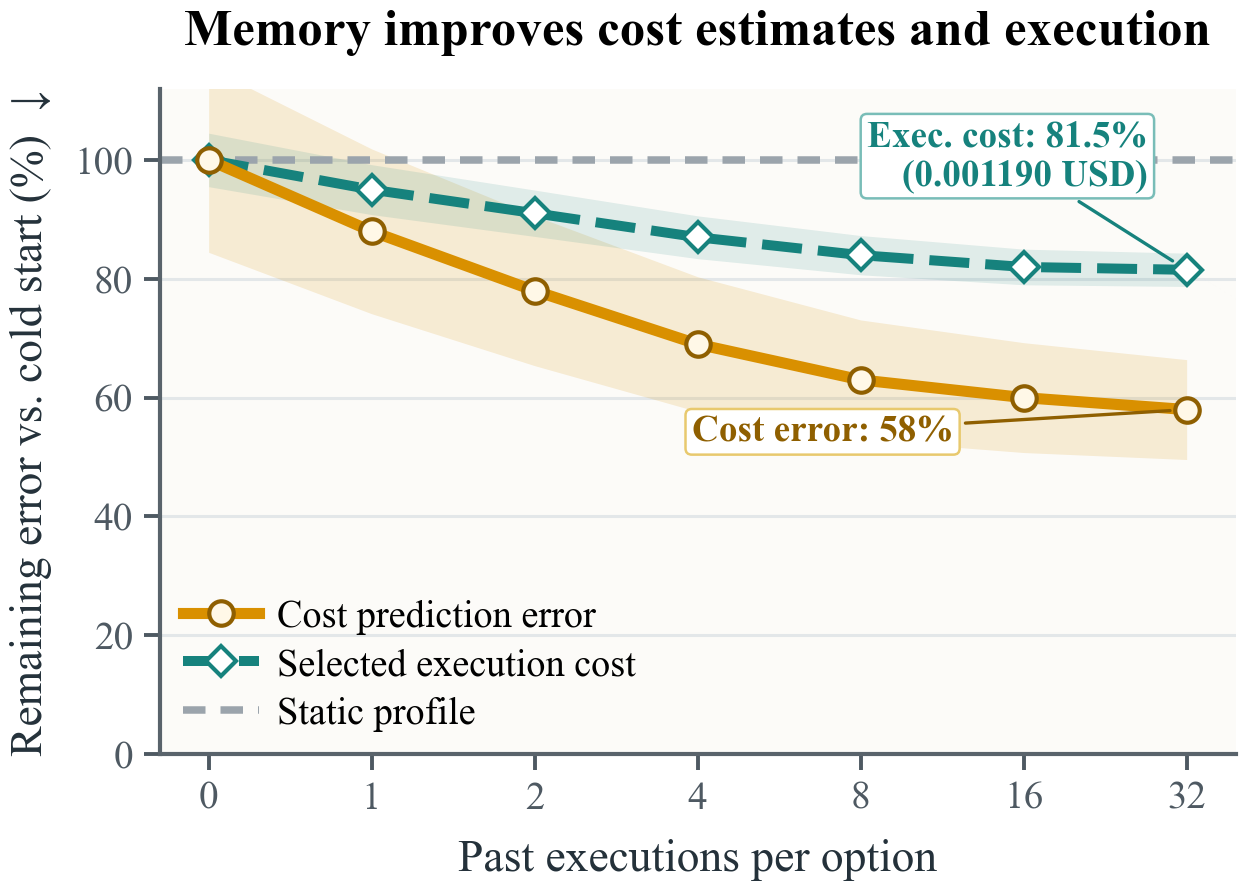}
\caption{Execution history and cost estimation. The horizontal axis counts
past executions per option. Cost
prediction error and selected execution cost are normalized separately
to their cold-start values.}
\label{fig:memory-cost}
\end{figure}

In Figure~\ref{fig:memory-cost}, prediction error and selected execution
cost both decrease as records accumulate. With 32 records per option,
they are 42.0\% and 18.5\% below their cold-start values, respectively.
Most of the improvement occurs in the early records. These trends show
that Bee can turn execution history into more accurate cost estimates
and less costly candidate selections, improving the information used
to allocate the remaining budget.

\FloatBarrier
\subsection{Budget and Efficiency Analysis}
EDE uses cost estimates to test affordability and user preferences to
rank feasible options. The preferred choice can therefore change even
for the same question when the spending limit and quality preference
change. We evaluate Economy, Balanced, and Quality on the same 120 video
questions, with each setting combining an execution limit and
preferences for quality and cost.

\begin{table}[!htbp]
\caption{Budget-aware personalized selection on the same 120 video questions. The per-question
execution caps for Economy, Balanced, and Quality are \$0.0025,
\$0.0045, and \$0.0075, respectively.}
\label{tab:budget}
\centering
\papertablesetup
\setlength{\tabcolsep}{4pt}
\begin{tabularx}{\linewidth}{P{0.15\linewidth}ZcZZZZ}
\toprule
\multirow{2.5}{*}{\textbf{Budget level}} &
\multicolumn{3}{c}{\textbf{Outcome and resources}} &
\multicolumn{3}{c}{\textbf{Selected model (\%)}} \\
\cmidrule(lr){2-4}\cmidrule(lr){5-7}
& \makecell{Accuracy $\uparrow$\\(\%)} &
\makecell{Execution cost $\downarrow$\\(USD/question)} &
Mean frames & G2.5 & Q3.5 & G3 \\
\midrule
Economy & 83.33 & 0.0005 & 11.67 & 65.83 & 20.00 & 14.17 \\
Balanced & 90.83 & 0.0007 & 16.73 & 73.33 & 7.50 & 19.17 \\
Quality & 94.17 & 0.0013 & 18.93 & 59.17 & 7.50 & 33.33 \\
\bottomrule
\end{tabularx}
\papertablenote{G2.5, Q3.5, and G3 denote Gemini 2.5 Flash,
Qwen3.5 Omni Flash, and Gemini 3 Flash, respectively.}
\end{table}

Moving from Economy to Quality increases accuracy from 83.33\% to
94.17\%, accompanied by higher mean execution cost
(Table~\ref{tab:budget}). The change involves both execution dimensions:
mean frame count rises from 11.67 to 18.93, and the share of Gemini 3
Flash increases from 14.17\% to 33.33\%. The settings therefore affect
both the model invoked and the amount of visual input supplied to it.

Gemini 2.5 Flash still handles 59.17\% of requests under Quality.
Bee therefore responds to users' combined spending limits and quality
preferences through selective model and input choices, retaining
economical execution options even when quality is prioritized.

\begin{figure}[!htbp]
\centering
\includegraphics[width=\textwidth]{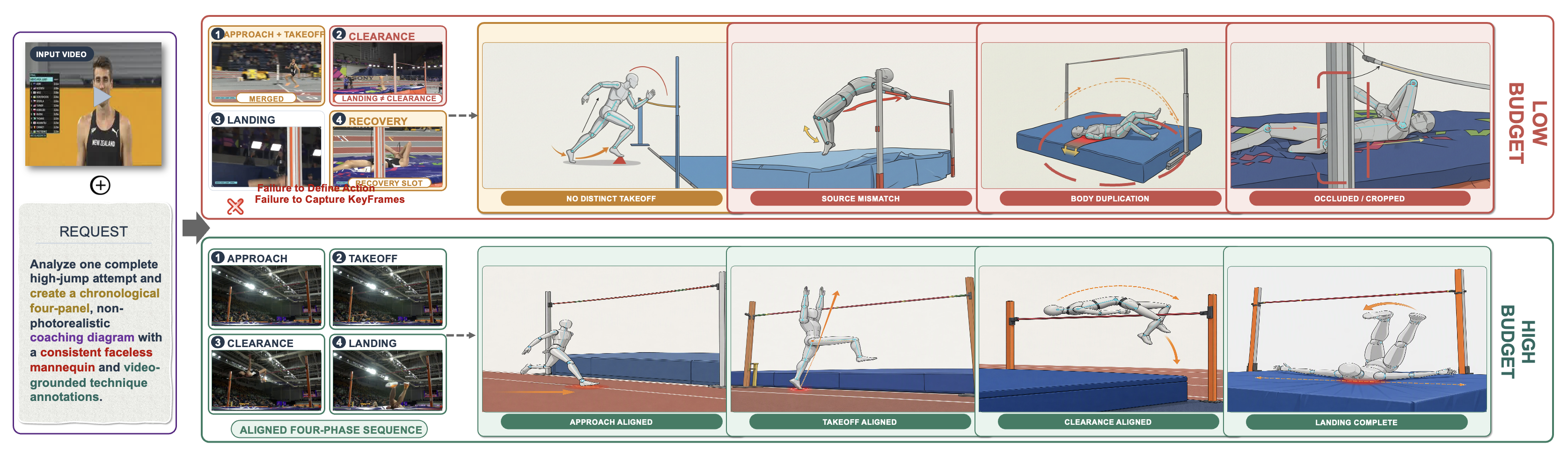}
\caption{Coaching diagrams for the high jump under different execution budgets.
The shared video and request appear on the left. The top and bottom rows
show selected keyframes and generated panels under \$0.50 and \$5.00
execution caps, respectively. The lower-budget result merges approach
and takeoff and uses a landing frame as clearance evidence; the
higher-budget result separates approach, takeoff, clearance, and landing
into a chronological sequence.}
\label{fig:workflow-cases}
\end{figure}

\FloatBarrier
\subsection{Workflow Visualization}
Figure~\ref{fig:workflow-cases} compares Bee's execution of a high-jump
coaching task under \$0.50 and \$5.00 execution caps. Both runs use the
same video, request, and capability workflow to produce the four
requested coaching panels. The lower-budget output misidentifies
action phases and carries these errors into the generated panels. The
higher-budget output distinguishes the four phases and presents a more
complete action sequence.

The comparison illustrates Bee's ability to adapt execution to different
spending limits and coordinate dependent media operations within a
fixed workflow. The selected visual evidence links understanding to
generation: better phase selection supports a more faithful final
sequence, while upstream errors can persist in the generated content.

\section{Conclusion}

We present {\method}, a budget-aware framework for multimodal agent execution. It groups alternative backends and runtime configurations into C-Cells, selects execution options through EDE, and updates its estimates using feedback stored in Execution Memory. BeeBench experiments show that Bee maintains strong task performance at lower execution cost and adapts its choices to different budgets across the evaluated multimodal workflows. Future work explores larger candidate pools and longer, dynamic workflows.

\FloatBarrier
\bibliography{arxiv/main}

% Include the supplementary material in the preprint.
\clearpage
\appendix
\section*{Appendix}
\setcounter{figure}{0}
\setcounter{table}{0}
\setcounter{equation}{0}
\renewcommand{\thefigure}{A\arabic{figure}}
\renewcommand{\thetable}{A\arabic{table}}
\renewcommand{\theequation}{A\arabic{equation}}
\renewcommand{\theHfigure}{app.\arabic{figure}}
\renewcommand{\theHtable}{app.\arabic{table}}
\renewcommand{\theHequation}{app.\arabic{equation}}

\section{BeeBench Construction and Evaluation}
\label{sec:appendix}
\label{sec:appendix-beebench}

\paragraph{Tasks and source separation}
BeeBench contains 588 video-understanding questions and 1,600 distinct workflow tasks. The questions use 49 Video-MME videos, with 12 questions per video covering four dimensions (global content, temporal relations, visual details, and reasoning) and three difficulty levels. Gemini-2.5-Pro constructs four-option questions with one correct answer. Validation checks unique answers, mutually exclusive distractors, supporting visual evidence, and agreement between the evidence interval and answer. Visual evidence takes precedence when subtitles conflict. The 588 questions are used only for evaluation and do not initialize, tune, or update candidate-quality records. Construction difficulty labels are not supplied to the evaluated agent. The multiple-choice invocation requires a single-character answer from the four option labels.

Each workflow template in Table~\ref{tab:appendix-workflow-templates} contains 160 tasks. Video-MME supplies T01--T03, T07, and T08; MagicBrush supplies T04; OpenS2V-Eval supplies T05; UltraVideo supplies T06, T09, and T10. Templates fix the input/output modalities, required operations, dependencies, modification goals, and preservation constraints. GPT-5.5 rewrites only the user-facing request while retaining these conditions. The evaluated agent receives the request and permitted source media, without reference paths, target artifacts, hidden answers, or generation-time reasoning. Records sharing upstream assets are grouped by \texttt{source\_group\_id}. Economy, Balanced, and Quality are alternative execution conditions of the same task, combining spending limits with quality/cost preferences; they are not additional base tasks.

\paragraph{Construction checks and paired conditions}
Question construction assigns exactly one item to each dimension/difficulty pair and records its answer, evidence interval, and difficulty rationale. Sets with missing or repeated pairs, malformed options, or invalid answer labels are rejected. Semantic auditing also removes questions that require dataset metadata, admit multiple defensible answers, or can be answered from common knowledge alone. Easy questions rely on one salient cue or short segment; medium questions combine cues or intervals; hard questions require fine distinctions, long-range dependencies, or multi-step evidence. Workflow rewriting is checked field by field against the canonical goal for the transformation, preserved content, output modality, and dependencies. Construction, execution, and judging use separate prompts and input fields. The three budget settings share the source assets, request, and acceptance conditions and are linked by \texttt{source\_case\_id}. Their spending limits depend on task difficulty, required stages, and legal candidates' cost range; construction does not prescribe per-step dollar allocations.

\begin{table}[!htbp]
\centering
\caption{Workflow templates; each contains 160 tasks.}
\label{tab:appendix-workflow-templates}
\small
\begin{tabularx}{0.72\linewidth}{@{}lX@{}}
\toprule
\textbf{ID} & \textbf{Task} \\
\midrule
T01 & Video speech transcription and summarization \\
T02 & Video-conditioned poster generation \\
T03 & Video soundtrack generation \\
T04 & Instruction-guided image editing \\
T05 & Reference-entity image-to-video generation \\
T06 & Multi-shot text-to-video generation \\
T07 & Audio cleanup, summarization, and replacement \\
T08 & Segmented long-video understanding \\
T09 & Video-to-video editing \\
T10 & Video extension \\
\bottomrule
\end{tabularx}
\end{table}

\paragraph{Success and quality}
Success requires a completed workflow, an existing and decodable artifact of the requested modality, no failed required stage, and all critical modification, preservation, and semantic conditions. Video tasks additionally require nontrivial motion. Let the four binary gates be \(g_i^{\mathrm{exec}},g_i^{\mathrm{mod}},g_i^{\mathrm{pres}},g_i^{\mathrm{sem}}\). For valid artifacts, the three quality dimensions are task alignment, preservation, and output quality, scored from 1 to 5 and equally weighted. Their scores are \(s_{i1},s_{i2},s_{i3}\), and
\begin{equation}
\begin{aligned}
a_i&=g_i^{\mathrm{exec}}g_i^{\mathrm{mod}}g_i^{\mathrm{pres}}g_i^{\mathrm{sem}},\qquad q_i=(s_{i1}+s_{i2}+s_{i3})/3,\\
\mathrm{TSR}&=\frac{100\%}{N}\sum_{i=1}^{N}a_i,\quad
Q_{\mathrm{all}}=\frac{1}{N}\sum_{i=1}^{N}q_i.
\end{aligned}
\label{eq:appendix-quality-all}
\end{equation}
Failures and invalid artifacts receive zero quality and remain in the denominator. Valid artifacts missing a semantic requirement may receive partial quality credit with \(a_i=0\). Primitive scores are averaged within their assigned dimension before averaging the three dimensions. For posters, alignment averages suitability and theme consistency, preservation measures main-subject consistency, and output quality measures visual integrity. For image editing, alignment measures instruction compliance, preservation averages unspecified-content and subject-identity preservation, and output quality measures naturalness. For reference-image video, alignment measures motion compliance, preservation averages identity and reference-attribute preservation, and output quality averages temporal consistency and visual quality. For transcription/summarization, alignment is \(1+4\,\mathrm{KeyFactRecall}\), preservation is meaning fidelity, and output quality is linguistic coherence. Success requires recall of at least 0.60, semantic fidelity of at least 4/5, compliant length, and no major hallucination. A favorable average quality score does not replace any critical success gate.

A GPT-5.5 judge evaluates anonymized artifacts using fixed rubrics, without system identities, selected APIs, routes, or costs. Judging begins after the system output is locked and uses the request, generated artifact, and permitted reference evidence. Image-editing evaluation presents the source image, system output, target reference, and edit mask together with the request and edit instruction. The reference represents one valid edit, and the mask identifies the intended region. The judge assesses compliance and preservation without requiring a pixelwise match and returns primitive scores with brief criterion-level evidence.

Judge-service failures are resolved before aggregation. Tasks receive equal weight, and budget settings are evaluated separately. At one budget setting, \(N=1{,}600\) for the full workflow set; a task-family aggregate uses its assigned instances as the denominator. Total cost is \(C_{\mathrm{agent}}+C_{\mathrm{execution}}\), including charged failed attempts and permitted retries.

\section{Candidate Profiles and Unified Scoring}
\label{sec:appendix-ede}

\paragraph{Capability and execution contracts}
A C-Cell specifies capability semantics and input/output modalities independently of its backend. For example, VideoUnderstanding is the operation; a selected model and frame count form one execution option. The Planner selects the operation, while the adapter translates its request into the chosen backend's supported arguments. Upstream text passes through context and media through registered artifact pointers. Thus, changing an implementation preserves the required operation and its downstream interface. A cell with one supported configuration reduces to backend selection.

A registered backend record contains its invocation identifier, model, enabled flag, routing tier, and static quality prior. The routing tier supplies \(r_z\) for tier adequacy, while the quality prior supplies \(\hat q_{z,t}\) only when no measured candidate record is available. Invocation metadata identifies the executable backend; the quality estimate supports comparison among its supported execution options.

\paragraph{Compatible options and requirements}
For C-Cell \(C_i\) at unfinished step \(j\), the compatible options are \(\mathcal Z_{j,t}=\{(a,\theta):a\in\mathcal A_i,\theta\in\Theta_i(a),H_i(a,\theta;x_j)=1\}\). The indicator enforces the input/output contract, backend support, and user hard requirements. Numeric output specifications remain fixed. The soft profile contains quality \(q\), precision \(p\), consistency \(\chi\), evidence scope \(v\), resource demand \(h\), difficulty \(d\), and task/user cost sensitivities \(b_T,b_U\). It uses the request, permitted media, and confirmed preferences, without evaluator-only answers.

The complete profile is \(h_j=(x_j,\mathbf x_{j,t})\), separating hard constraints from soft demands. The deterministic Step Profiler derives difficulty and active resource demands from the planned instruction, quality requirement, capability contract, and visible media metadata without an additional language-model call. The Planner supplies stage-level cost sensitivity \(b_T\), while the Budget Handler supplies user-level sensitivity \(b_U\). Only dimensions declared for the invoked C-Cell are active. Unspecified settings are chosen only from backend-supported configurations. A preference for lower cost changes the ranking of compatible options without changing the output contract or spending limit.

The Planner sets \texttt{quality\_need} to economy when a basic valid output is sufficient, balanced for ordinary quality-sensitive work, and quality when semantic fidelity, preservation, or artifact quality is critical. Cost sensitivity is high when economizing has limited task impact, low when it could damage a critical stage, and medium otherwise. The fields describe different requirements: a stage can demand high quality while preferring the cheaper of several suitable candidates.

Quality demand and model tier map Economy, Balanced, and Quality to \(0.12,0.58,1.0\). Coverage maps low, medium, and high to \(0.08,0.55,1.0\); precision and consistency map them to \(0,0.45,0.9\). Evidence scope maps single, local, and global to \(0,0.45,0.9\), difficulty maps easy, medium, and hard to \(0.20,0.55,0.86\), and task cost sensitivity maps low, medium, and high to \(0.25,0.50,0.85\), respectively. Numeric sensitivities are clipped to \([0,1]\). User sensitivity defaults to 0.5; values above one are divided by three before clipping. Missing precision, consistency, and scope default to zero. Missing quality or coverage follows difficulty intervals \(d\leq0.35\), \(0.35<d\leq0.70\), and \(d>0.70\).

\paragraph{Resource mappings and normalization}
Video understanding uses frame count as its resource axis and \(h=\max(\mathrm{coverage},0.75p,\allowbreak0.65v,0.55\chi)\). Image generation/editing uses the maximum of quality and resolution axes, with \(h=\max(q,0.80p,0.70\chi)\). Quality modes low, medium, high, and auto map to \(1,2,3,2\). For image resolution \(W\times H\), the axis is \(\operatorname{clip}_{[1,4]}(2+\tfrac12\log_2\max(1,WH/1024^2))\). Missing or unparsed image settings use 2.

For Text2Video and Image2Video, video extension, and music generation, the resource axis and demand are
\[
\begin{aligned}
A_i(\theta)&=\max(\mathrm{duration\_seconds}/5,\mathrm{resolution}_p/720),\\
h&=\max(q,0.75p,0.60\chi,\mathrm{duration\_need}).
\end{aligned}
\]
Absent components are zero. Standard and long duration demands map to 0 and 1. Other cells have no varying resource axis. The complete supported parameter tuple remains the candidate identity.

Within the current pool, define \(\mathcal N_j(x)=\operatorname{clip}_{[0,1]}((x-x_{\min})/\max(\epsilon,x_{\max}-x_{\min}))\), with \(\epsilon=10^{-8}\). Set \(Q=\mathcal N_j(\hat q_{z,t})\) and \(C=\mathcal N_j(\hat c_{j,t}(z))\). Constant attributes map to zero. The resource value \(P\) uses strictly positive axis values for its extrema; nonpositive values map to zero. Set \(I=1\) only if positive values vary by more than \(\epsilon\); otherwise \(I=P=0\). For model-tier value \(r_z\),
\begin{equation}
\begin{aligned}
F_{\mathrm{tier}}=\max(0,1-|r_z-q|),\qquad F_{\mathrm{param}}=I\max(0,1-|P-h|).
\end{aligned}
\end{equation}
All C-Cells use the same score:
\begin{equation}
\begin{aligned}
g_i(\mathbf x,z)={}&\alpha_qQ+\alpha_pP+\alpha_{\mathrm{sync}}QP+0.22F_{\mathrm{tier}}+0.10F_{\mathrm{param}}-\alpha_cC\\
&-0.65\max(0,r_z-q)+\kappa(m_z-0.5).
\end{aligned}
\label{eq:appendix-generic-score}
\end{equation}
The optional semantic-fit score \(m_z\in[0,1]\) is neutral at 0.5; automatic matching is disabled by default, with default weight \(\kappa=0.25\) when enabled. With an explicit quality, coverage, precision, consistency, or scope field, set \(d_0=0.35d\) and \(\alpha_d=0.06\); otherwise set \(d_0=d\) and \(\alpha_d=0.18\). Define \(R_j=\max(d_0,q,p,\chi,Ih)\) and \(F=\operatorname{clip}_{[0.5,1.8]}(0.7+0.6b_T+0.4b_U)\). The coefficients are
\begin{equation}
\begin{aligned}
\alpha_q&=0.18+0.90q+0.22p+0.18\chi+\alpha_d d,\\
\alpha_p&=I(0.05+0.90h^2+0.15p+0.12v),\\
\alpha_{\mathrm{sync}}&=I(0.05+0.68R_j),\\
\alpha_c&=\max(0.08,(1-0.72R_j)F),\\
\lambda_{r,j}&=\operatorname{clip}_{[0.3,1.5]}(0.5+0.8R_j).
\end{aligned}
\label{eq:appendix-scoring-coefficients}
\end{equation}
Utility is \(u_{j,t}(z)=s_j[g_i(\mathbf x_{j,t},z)-\lambda_{r,j}\hat f_t(z)]\), where \(s_j=\max(0.1,s_{C_i}^{\mathrm{cfg}})\) and configured importance defaults to one. Profiles, options, coefficients, and estimates remain fixed during each allocation solve.

Here \(q\) is requested quality, whereas \(Q\) is the normalized candidate-quality estimate. The adequacy terms compare the candidate tier and resource setting with demand; the \(QP\) term couples the quality estimate with the resource axis. Normalized \(C\) affects preference ranking, while affordability uses dollar charges. The failure penalty is subtracted once before multiplication by \(s_j\). These scores compare execution options under current requirements rather than predict the final workflow quality score.

For fixed cost sensitivities, increasing requirement pressure raises the failure penalty and lowers the cost weight until their clipping limits apply. When the resource axis does not vary, \(I=P=0\) removes resource-fit and quality/resource coupling terms, so the shared rule also applies to cells whose choices differ only by backend.

\section{Execution Memory and Cost Estimation}
\label{sec:appendix-ccells-profiles}

\paragraph{Initialization and record identity}
Candidate quality is indexed by the C-Cell, API, and complete configuration tuple. Independent capability tests initialize \(\bar q_z^0=(n_z^0)^{-1}\sum_{\ell=1}^{n_z^0}y_{z,\ell}\) from actual scored outputs \(y_{z,\ell}\in[0,1]\). The record retains its count and feedback source. An unmeasured candidate uses its configured prior (fallback 0.8), without counting that prior as an observation. API-level records separately retain usage, latency, service counts, cost predictions, and confirmed-billing statistics.

\begin{table}[!htbp]
\centering
\caption{Configured reference-cost anchors per standard workload.}
\label{tab:appendix-ccell-units}
\small
\begin{tabularx}{\linewidth}{@{}Xr@{\hspace{3em}}Xr@{}}
\toprule
\textbf{C-Cell} & \textbf{USD} & \textbf{C-Cell} & \textbf{USD} \\
\midrule
Audio2Text & 0.0019404 & MusicGeneration & 0.0600000 \\
ImageUnderstanding & 0.0054405 & Text2Video & 0.4410000 \\
VideoUnderstanding & 0.0027122 & Image2Video & 0.4410000 \\
TextGeneration & 0.0025310 & VideoExtension & 0.7971075 \\
Text2Audio & 0.0035280 & VideoEditing & 0.4410000 \\
VoiceConversion & 0.0044100 & VideoTool & 0 \\
Text2Image & 0.0294000 & ImageTool & 0 \\
Image2Image & 0.0294000 & AudioTool & 0 \\
\bottomrule
\end{tabularx}
\end{table}

Standard workloads are 60 seconds of mono 16\,kHz speech for Audio2Text; one image with maximum edge at most 1024, 1K input tokens, and 500 output tokens for ImageUnderstanding; eight uniformly sampled full-video frames with maximum edge 384, JPEG quality 60, and low detail for VideoUnderstanding; and 1K input/500 output tokens for TextGeneration. Text2Audio uses 300 Chinese characters; VoiceConversion uses 300 Chinese characters and approximately 60 seconds of speech with a preregistered voice. Text2Image generates one \(1024\times1024\) image; Image2Image edits one input with maximum edge at most 1024 to the same output size. MusicGeneration uses approximately 30 seconds of instrumental background music. Text2Video and Image2Video generate 5-second 720p outputs. VideoEditing uses source and output videos of that specification, and Image2Video's reference image has maximum edge at most 1024. VideoExtension adds 5 seconds at 720p. VideoTool/ImageTool use one local operation; AudioTool processes at most 60 seconds. Local tools have zero external API charges but retain runtime and failure records. Table~\ref{tab:appendix-ccell-units} gives calibration anchors; candidate charges follow provider prices and observed usage.

\paragraph{Attributable feedback}
With Memory updates enabled, an explicit candidate-attributable score \(y\in[0,1]\) updates
\begin{equation}
\bar q_z^+=\bar q_z+\frac{y-\bar q_z}{n_z+1},\qquad n_z^+=n_z+1.
\label{eq:appendix-quality-update}
\end{equation}
Here \(n_z\) counts scored observations for the candidate, distinct from the API attempt count \(N_{a,t}\). The first valid score initializes an unmeasured record. Zero is valid feedback; missing feedback leaves quality unchanged. Service success alone is not a semantic score, and a final workflow score is not assigned to every upstream candidate. Each attempted call records incurred usage, cost, latency, and service outcome. Pre-call incompatibility, budget stops, invalid upstream input, and evaluator outages are recorded separately from attributable API failures.

Feedback may come from a direct task metric, explicit user feedback, or an independent content evaluation. The interface accepts an existing finite score on a consistent normalized scale with an identified source and does not itself invoke a language model. Candidate records retain feedback provenance, counts by source, and update timestamps. Hidden evaluation answers are excluded from online feedback. A contract-valid but semantically weak output counts as a service success; its quality mean changes only when an attributable score is available.

\paragraph{Cost and failure estimates}
For workload multiplier \(s_i^C(h_j,\theta)>0\), normalize an observation as \(c_{a,k}^{\mathrm{std}}=c_{a,k}^{\mathrm{obs}}/s_i^C(h_j,\theta)\). The first usable observation initializes the predictor; subsequent observations use
\begin{equation}
\hat c_{a,t}^{\mathrm{std}}=0.75\hat c_{a,t-1}^{\mathrm{std}}+0.25c_{a,t}^{\mathrm{std}}.
\label{eq:appendix-cost-update}
\end{equation}
Candidate charge is \(\hat c_{j,t}(z)=\hat c_{a,t}^{\mathrm{std}}s_i^C(h_j,\theta)\). Conversion follows provider billing units; unsupported conversions use candidate-specific calibration. Token prices use \(C_{\mathrm{usd}}=n_{\mathrm{in}}p_{\mathrm{in}}/10^6+n_{\mathrm{out}}p_{\mathrm{out}}/10^6\). Usage, latency, and confirmed billing retain their own means and counts. If API \(a\) has \(N_{a,t}>0\) attempts and \(S_{a,t}\) service successes, \(\hat f_t(z)=1-S_{a,t}/N_{a,t}\); with no observations, \(\hat f_t(z)=1-S_a^{\mathrm{cfg}}\). Content quality and service reliability remain separate.

The workload multiplier follows the provider's image-count, resolution, duration, token, or service-tier units; it does not assume continuous linear scaling. Each call retains selected parameters and the source of its cost observation. Confirmed billed charges remain separate from usage-based predictions. Latency is an operating statistic and does not impose a deadline in the allocation objective. Usable output delivery, including download and decoding, belongs to the service boundary.

\paragraph{Strategy experience and update controls}
Once a task result is locked, the strategy summarizer receives its identifier, request, realized path, total cost, latency, modality summary, and timestamp. It merges successful experience with useful cold-start rules into concise guidance for the same high-level intent category. Raw media, hidden labels, and answers are excluded. Failure records retain the failed stage, cause, and avoidance rule separately from successful strategies. Summary entries are normalized, deduplicated, and limited in number and length; invalid JSON or no usable entry leaves the previous experience pool intact.

Strategy records, candidate-quality records, API operating profiles, and the active task ledger are stored separately. The Planner reads completed-task strategies and relevant user preferences; EDE reads candidate and operating estimates available at decision time. Disabling Memory updates retains the initial records without adding strategy, quality, cost, latency, or reliability observations for selection. Inputs, outputs, accounting, and failure exclusions continue to advance. Compared conditions start from the same initial snapshot without inheriting each other's updates. Later feedback can affect subsequent decisions but cannot revise a locked result or an executed trace.

\section{Budget Allocation and Runtime Protocol}
\label{sec:appendix-ede-budget}

\paragraph{Intent and planning interface}
The intent classifier returns a high-level category and, for understanding requests, a local sub-intent. Same-category retrieval supplies reusable strategies and failure-avoidance guidance, excluding raw answers, evaluation labels, candidate scores, and other tasks' media. The Planner works backward from the requested artifact to construct the smallest sufficient capability path. Each step records its identifier, C-Cell, instruction, input dependency, quality requirement, and cost sensitivity, without prescribing an API, configuration, or dollar allocation. An explicit budget does not remove semantically necessary stages. Sub-intent provides a local hint without broadening retrieval. Each invocation receives its local step description and explicit upstream context; general video understanding adds no generic instruction that could change the requested semantics.

Before allocation, the runtime validates the dependency graph and output contracts. Each step uses one primary C-Cell and consumes user input or a preceding step's output; the final modality must match the requested deliverable. Intermediate cells are included only when they produce the representation required by a successor. Local instructions retain the requested subject, preservation, style, motion, and output constraints.

\paragraph{Shared execution balance}
The supplied budget \(B^{\mathrm{user}}\) is an upper limit on capability-execution spending. After calls \(\ell<t\), the balance is \(B_t=B^{\mathrm{user}}-\sum_{\ell<t}C_\ell^{\mathrm{obs}}\), including charges for failed calls and retries. Agent operations do not consume this allowance but remain part of total cost. All unfinished steps share the balance. Requirements and charges for steps awaiting predecessor outputs are provisional and refreshed when those outputs arrive.

\paragraph{DP discretization and solution}
Reindex the \(m\) unfinished steps, with \(K_j\) candidates per step. Let \(u_{jk}\) and \(\hat c_{jk}\) be candidate utility and estimated dollar charge. The default monetary unit is \(\Delta=10^{-5}\) USD, with explicit overrides permitted. Round charges upward and the budget downward:
\begin{equation}
w_{jk}=\lceil\hat c_{jk}/\Delta\rceil,\qquad M=\lfloor B_t/\Delta\rfloor.
\label{eq:appendix-dp-rounding}
\end{equation}
The state \(D_j(b)\) is the highest utility for assigning one candidate to each of the first \(j\) steps using exactly \(b\) units:
\begin{equation}
\begin{aligned}
D_0(0)&=0,\quad D_0(b)=-\infty\ (b>0),\\
D_j(b)&=\max_{\substack{1\leq k\leq K_j\\w_{jk}\leq b}}
\{D_{j-1}(b-w_{jk})+u_{jk}\},\\
b^*&\in\arg\max_{0\leq b\leq M}D_m(b).
\end{aligned}
\label{eq:supp-dp}
\end{equation}
Backtracking from \((m,b^*)\) recovers one candidate per unfinished step. If every terminal value is \(-\infty\), the allocation is infeasible. Maximizing over \(b\leq M\) permits unused budget. Time complexity is \(O(M\sum_jK_j)\), with \(O(M)\) rolling values and \(O(mM)\) backtracking records. Upward charge rounding adds less than \(\Delta\) per option; downward budget rounding discards less than \(\Delta\). This is conservative for estimated charges and can exclude an allocation feasible before rounding. Optimality concerns the discretized additive utility with fixed estimates at the current round.

The recurrence assigns candidate \(k\) to step \(j\) after the preceding steps consume \(b-w_{jk}\) units. Considering every candidate and reachable predecessor state exhausts the feasible allocations of the first \(j\) steps. The monetary increment controls precision and computation independently of the user's limit. Under the same estimates and discretization, allocations obtained with separate stage allowances are considered whenever they satisfy the shared constraint. EDE can therefore trade expenditure across steps without prescribing fixed budget fractions. This comparison concerns current additive utilities, not realized end-to-end quality.

\paragraph{Execution and reallocation}
Without an explicit limit, EDE selects the highest-utility option per unfinished step. With one unfinished step and a budget, it selects the highest-utility affordable option directly; with several steps, it uses DP. Only the next input-ready step is dispatched. The adapter checks its input/output contract and refreshed estimate \(\hat c_t^{\mathrm{prep}}(z)\leq B_t\); a failed check excludes that option for the current input and triggers reselection before dispatch. An attempted call updates the balance using its realized charge. The call index \(t\) counts executed attempts, including failures. A valid output is materialized, decoded, registered, and passed to successors. A text path alone does not establish a media connection. An attributable service or artifact-delivery failure blacklists the candidate for the current task. After either success or failure, EDE refreshes inputs, compatible options, estimates, and balance and reallocates. Operations are revised only when the required workflow changes. Execution stops on completion or when no executable affordable option remains; ties follow a fixed identifier order.

\end{document}